\documentclass{article}
\PassOptionsToPackage{numbers,sort&compress}{natbib}
\usepackage[sglblindworkshop,preprint]{neurips_2026}
\usepackage[T1]{fontenc}
\usepackage[utf8]{inputenc}
\usepackage{amsmath,amssymb}
\usepackage{booktabs}
\usepackage[table]{xcolor}
\definecolor{TableHead}{HTML}{DCE6F2}
\definecolor{MethodTint}{HTML}{EAF0F8}
\definecolor{ReferenceTint}{HTML}{FCEEDC}
\usepackage{graphicx}
\usepackage{microtype}
\usepackage{placeins}
\usepackage{enumitem}
\usepackage[hidelinks]{hyperref}
\usepackage{url}

\workshoptitle{Agenthon}
\makeatletter
\renewcommand{\@noticestring}{Manuscript prepared for the Agenthon 2026 Workshop at NeurIPS.}
\makeatother

\title{FinBACE: Branch-Aware Credit Assignment for Evidence Seeking in Financial Risk Investigations}

\author{%
\mdseries
Suyang Zhong$^{1,2,\dagger}$ \quad
Jingzhe Zhu$^{1,\dagger}$ \quad
Xutian Chen$^{1}$ \quad
Gaopeng Wang$^{2}$\\
Qingqing Sun$^{1,*}$ \quad
Shuai Chen$^{1,*}$ \quad
Tianyi Zhang$^{1,*}$\\
$^{1}$Ant International \quad
$^{2}$Xiamen University\\
$^{\dagger}$These authors contributed equally to this work.\\
$^{*}$Corresponding authors.
}

\begin{document}
\maketitle

\begin{abstract}
Financial risk investigations require an agent to request missing evidence and stop when further requests are no longer needed. Grouped reinforcement learning can lose corrective feedback for these decisions: when all sampled responses choose the wrong ask-or-stop branch and receive the same reward, their centered reward advantages vanish. We introduce FinBACE, a branch-aware credit estimator that compares question quality among eligible CONTINUE responses and adds bounded negative credit to all-wrong groups after native advantage estimation. The estimator reuses existing task scores and labels without additional judge calls, a learned critic, or extra rollouts. On offline financial expert trajectories, FinBACE restores stopping under GRPO, while ablations distinguish the roles of question and branch credit. An independent GRPO experiment on the public RealMedConv test set reproduces stopping recovery with similar conditional question-quality scores. These findings identify branch-aware credit assignment as a practical approach to learning evidence selection and stopping.
\end{abstract}

\section{Introduction}

    Financial risk investigations often begin with incomplete records. Investigators may need to clarify a merchant's activities, its counterparties, and the movement of funds before they can assess the case. An agent that supports this work must identify the evidence needed next and decide when the record is sufficient to stop. Irrelevant questions consume expert time, while premature stopping leaves material gaps unresolved. Asking and stopping form a coupled policy that needs training signals for both evidence acquisition and the decision to stop.
    
    Recent financial research evaluates the evidence and reasoning behind model outputs. FinChain checks intermediate financial reasoning against verifiable symbolic computations, while FinSight studies the production of evidence-grounded financial research reports~\citep{xie2026finchain,jin2026finsight}. Risk investigation also requires deciding which evidence to obtain before producing an assessment. A request should address an unresolved fact in the current record, and the need for further requests changes as evidence accumulates. Evaluating this policy therefore requires examining both the information requested and whether further evidence acquisition is appropriate for the current investigation state.
    
    Proactive interaction provides a way to learn these decisions from expert workflows. Learn-to-Ask uses later observations from offline expert interactions to supervise information targets and ask-or-stop decisions~\citep{wei2026grounded}. Such supervision can distinguish a useful question from an incorrect branch choice, but the resulting policy still needs to learn both behaviors. An agent can ask relevant questions whenever it continues and nevertheless fail to stop. Question-quality metrics cannot reveal this failure when they are evaluated only after a correct CONTINUE decision. The task calls for comparisons among valid questions and corrective feedback for incorrect branch decisions.
    
    This distinction matters when task scores are converted into policy advantages. Group-relative policy optimization compares responses generated for the same context~\citep{shao2024deepseekmath}. When valid questions receive different rewards, this comparison supplies a useful preference. When all sampled responses choose the wrong branch and receive the same reward, centering removes the reward-driven signal. Increasing the weight of a question reward does not resolve that group because no sampled response has made a valid branch choice. The task scorer identifies the branch error, but the grouped estimator discards this supervision when constructing the advantages used to update the policy.
    
    We introduce FinBACE, a branch-aware credit estimator for evidence seeking in financial risk investigations. Question-quality credit compares only eligible, correctly continued responses. Branch-recovery credit supplies a bounded negative correction when every sampled response misses the target branch. The corrections are added after native advantage estimation without re-centering, preserving question comparisons while retaining feedback for an all-wrong branch group. The task reward, parent loss formulation, and rollout budget remain unchanged.
    
    Our contributions are as follows:
        \begin{itemize}[leftmargin=*, nosep]
            \item \textbf{Analysis of lost branch feedback.} We characterize the loss of branch feedback in grouped policy learning for evidence-seeking agents and derive the expected direction of a branch correction under independent on-policy sampling of full model responses. The analysis connects an identifiable ask-or-stop error to the training signal discarded by reward centering.
            \item \textbf{Branch-aware credit estimation.} We introduce FinBACE, combining zero-sum question credit among eligible CONTINUE responses with bounded negative credit for all-wrong branch groups. It reuses existing scores and labels without additional judge calls, a learned critic, or extra rollouts.
            \item \textbf{Financial and cross-domain validation.} We evaluate FinBACE on an offline financial corpus constructed from 150 trajectories recorded by financial experts on OneDay and on the public RealMedConv test set with independently trained medical policies. Matched financial comparisons and component ablations distinguish question-quality gains from branch recovery. Under GRPO, FinBACE recovers all 15 missed STOP decisions on the financial development set and raises medical stopping accuracy from 0 to 79.83\% with similar conditional question quality.
        \end{itemize}

\section{Related Work}

    \subsection{Financial Analysis and Risk Investigation}
    
    Financial language-model evaluation covers numerical reasoning, domain understanding, and professional analysis. FinQA and ConvFinQA test reasoning over financial records, while FinBen broadens evaluation to multiple financial tasks~\citep{chen2021finqa,chen2022convfinqa,xie2024finben}. FinSearchComp, FinChain, and FinSight extend this line of work to financial search, verifiable reasoning, and evidence-grounded research~\citep{hu2026finsearchcomp,xie2026finchain,jin2026finsight}. Financial risk investigation requires selecting the next evidence request and deciding when to stop. FinBACE studies credit assignment for these coupled decisions.
    
    \subsection{Proactive Information Acquisition}
    
    Proactive interaction makes information acquisition part of the policy. SeekBench evaluates grounding, recovery, and assessment of evidence sufficiency in information-seeking agents~\citep{shao2026seekbench}. Reasoning While Asking combines uncertainty-aware supervised fine-tuning with user-simulator-based policy optimization to interleave reasoning and clarification~\citep{chen2026reasoningasking}. Learn-to-Ask derives information targets and ask-or-stop rewards from later observations in offline expert interactions~\citep{wei2026grounded}. We adopt this hindsight supervision and reward structure for financial investigation policies.
    
    \subsection{Policy Optimization and Credit Assignment}
    
    Critic-free reinforcement learning methods differ in their baselines, normalization, and treatment of policy ratios. GRPO forms prompt-specific group-relative advantages, RLOO uses a leave-one-out baseline, and REINFORCE++ studies batch-level normalization~\citep{shao2024deepseekmath,ahmadian2024back,hu2025reinforce}. GSPO introduces sequence-based importance ratios, whereas CISPO clips importance-sampling weights~\citep{zheng2025gspo,minimax2025m1}. These differences motivate testing the same credit correction under GRPO, GSPO, and CISPO.
    
    Credit assignment in grouped learning also extends to reasoning processes. Sullivan and Koller show how shared trajectory prefixes induce implicit process rewards under GRPO and propose a correction for process-step frequency~\citep{sullivan2026grpoprm}. VeriGate introduces process-reward supervision for groups whose verifier rewards are all zero~\citep{agrawal2026verigate}. FinBACE assigns credit at the level of evidence requests and ask-or-stop decisions. It compares question scores among eligible CONTINUE responses and adds bounded negative credit to all-wrong branch groups after native advantage estimation. The combined advantage retains this branch feedback because the correction is not re-centered.

\section{FinBACE: Branch-Aware Credit Estimation}

    \begin{figure}[t]
    \centering
    \includegraphics[width=\linewidth]{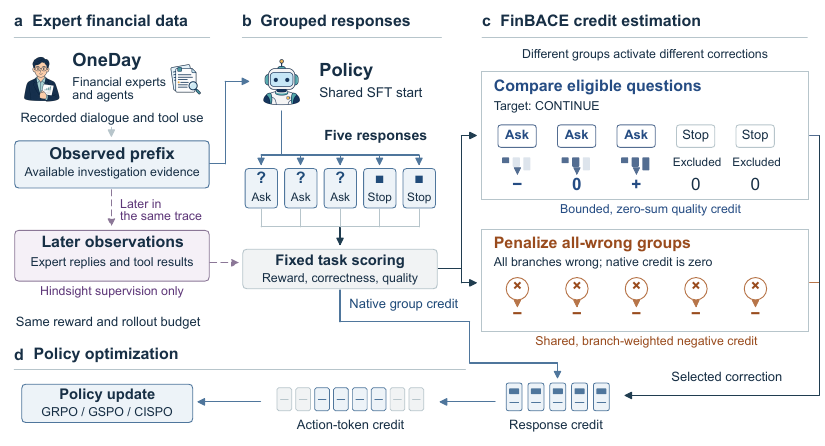}
    \caption{FinBACE training workflow. Recorded OneDay prefixes are policy inputs; later expert evidence supplies hindsight targets for scoring only. Five responses per context are evaluated with the unchanged task scorer. Eligible CONTINUE responses receive zero-sum question credit. Groups in which every response misses the target branch receive bounded negative branch credit. These mutually exclusive corrections are added after native advantage estimation and are not re-centered.}
    \label{fig:framework}
    \end{figure}

    \subsection{Task supervision and grouped rewards}
    
    For a recorded investigation context $x$, the policy generates a response $y$. A parser extracts an action $a$ and a decision $s\in\{\mathrm{CONTINUE},\mathrm{STOP}\}$. Financial actions use structured JSON, with malformed decisions marked invalid. Hindsight processing supplies an information target $I^*(x)$ and a decision label $s^*(x)$. Later observations are used only to construct supervision; they do not enter the policy's input for that context. The STOP label marks the expert-recorded end of evidence requests, while the final risk outcome remains a separate case assessment.
    
    Let $d_i=\mathbf{1}[s_i=s^*]$ indicate branch correctness for response $i$, with invalid decisions assigned zero. The question score $q_i\in\{0,0.5,1\}$ measures whether a question fails to target, partially targets, or fully targets the reference information. For a correct STOP, we set $q_i=1$. The question and decision scores combine with the format score $f_i$ in the Learn-to-Ask reward~\citep{wei2026grounded}:
    \begin{equation}
     R_i=d_i(1+2q_i)+f_i.
     \label{eq:reward}
    \end{equation}
    In the financial protocol, format credit is conditioned on a valid, correct branch decision. For a correct CONTINUE response, $f_i=1$ for a single question, $f_i=0.5$ for two questions, and $f_i=0$ for no question or at least three questions. For a correct STOP response, $f_i=1$ only when the normalized action matches the canonical stop form; otherwise, $f_i=0$. Incorrect or invalid financial decisions receive zero decision, question, and format credit.
    
    For $G$ sampled responses to the same context, the grouped advantage is
    \begin{equation}
     A_i^{\mathrm{group}}=
     \frac{R_i-\overline{R}}{\operatorname{sd}(R)+\epsilon},
     \label{eq:group}
    \end{equation}
    where $\operatorname{sd}$ is the sample standard deviation and $\epsilon>0$ is a small stabilizing constant. This estimator already ranks valid questions when their rewards differ. If every response chooses the wrong branch, however, all financial rewards are zero and the reward-driven advantage vanishes. Figure~\ref{fig:framework} shows how FinBACE separates question-quality comparisons from branch recovery.
    
    \subsection{Question-quality credit}
    
    FinBACE compares question quality within eligible continuations so that branch errors and format failures do not determine the baseline or scale of this comparison. Let $\mathcal{E}$ contain responses whose gold and predicted decisions are both CONTINUE and whose quality mask permits comparison. A financial response is eligible only if it has a scoreable reference target and full format credit, including the single-question constraint. With question-credit weight $\lambda_Q$ and magnitude bound $c>0$, the eligible scores define the following term when $|\mathcal{E}|\geq2$ and $\operatorname{sd}(q_{\mathcal E})>\epsilon$:
    \begin{align}
     z_i&=\operatorname{clip}\!\left(
     \lambda_Q\frac{q_i-\overline{q}_{\mathcal E}}
     {\operatorname{sd}(q_{\mathcal E})+\epsilon},-c,c\right),
     \qquad i\in\mathcal E,\\
     Q_i&=\frac{z_i-\overline{z}_{\mathcal E}}
     {\max\!\left(1,\max_{j\in\mathcal E}|z_j-\overline{z}_{\mathcal E}|/c\right)}.
     \label{eq:quality}
    \end{align}
    Otherwise, question credit is zero. Responses outside $\mathcal E$ also receive $Q_i=0$. Re-centering gives $\sum_{i\in\mathcal E}Q_i=0$, and the final normalization ensures $|Q_i|\leq c$ even after clipping and re-centering.
    
    Question credit strengthens the quality preference supplied by the task scorer within $\mathcal E$. When every response is eligible and format credit is constant, it reinforces the native quality ranking. When eligibility differs across responses, it retains a separate quality comparison among eligible continuations.
    
    \subsection{Branch-recovery credit}
    
    Let $p_{s^*}$ be the frequency of the gold branch in the training labels, $\lambda_D$ the branch-credit weight, and $\alpha$ its base scale. When no sampled response chooses the target branch, every response receives the same bounded branch-recovery credit:
    \begin{equation}
     D_i=-\mathbf{1}\!\left[\sum_{j=1}^Gd_j=0\right]
     \min\!\left(c,\frac{\lambda_D\alpha}{\sqrt{2p_{s^*}}}\right).
     \label{eq:decision}
    \end{equation}
    Negative credit discourages the incorrect actions sampled in an all-wrong group. The inverse-square-root frequency factor increases its magnitude for a rarer target branch, and clipping bounds it by $c$. Branch frequencies are computed from the training labels and remain fixed throughout optimization.
    
    The all-wrong event depends on the sampled responses, so the shared negative correction carries branch information. Let $b_\theta(x)$ be the correct-branch probability and $\kappa_x$ the clipped magnitude in Equation~\eqref{eq:decision}. For independent on-policy samples, its expected full-sequence score-function update before policy clipping or length normalization is
    \begin{equation}
     \mathbb{E}\!\left[
     \frac{1}{G}\sum_{i=1}^G D_i\nabla_\theta\log\pi_\theta(y_i\mid x)
     \right]
     =\kappa_x(1-b_\theta(x))^{G-1}\nabla_\theta b_\theta(x).
     \label{eq:branch_direction}
    \end{equation}
    The expected correction follows an ascent direction for correct-branch probability, weighted toward contexts likely to produce an all-wrong group. Appendix~\ref{app:branch} provides the derivation. The parent training loss applies this signal through action masks, importance ratios, and clipping.
    
    \subsection{Combined training signal}
    
    FinBACE adds question and branch credit to the native policy advantage:
    \begin{equation}
     A_{i,t}=A^{\mathrm{native}}_{i,t}+m_{i,t}(Q_i+D_i),
     \label{eq:final}
    \end{equation}
    where $m_{i,t}$ is the existing action-token mask. In the grouped-reward implementations studied here, $A^{\mathrm{native}}_{i,t}=m_{i,t}A_i^{\mathrm{group}}$. Question and branch credit cannot be active in the same group: question credit requires correct CONTINUE responses, whereas branch credit requires that every response be incorrect. Thus, $|Q_i+D_i|\leq c$ for every sampled policy response.
    
    The parent loss uses this advantage without re-centering or rescaling. Re-centering would remove the common branch correction and recreate the failure in Equation~\eqref{eq:group}. Setting $\lambda_Q=\lambda_D=0$ recovers the native estimator. The shared settings are $\lambda_Q=0.25$, $\lambda_D=1$, $\alpha=0.25$, $c=0.5$, and $\epsilon=10^{-6}$; each component run sets one credit weight to zero while keeping the other unchanged.
    
    Matched comparisons retain the task reward, importance-ratio construction, clipping settings, and sampling budget. Computing the credit terms requires only group statistics over existing scores and labels, with no additional judge calls, learned critic, or rollouts.

\section{Experiments}

    \subsection{Financial data and training protocol}
    
    We construct an offline corpus from 150 Chinese financial risk investigation trajectories recorded through OneDay, an internal platform used by financial industry experts. Each trajectory contains expert--agent dialogue, associated tool calls, and subsequent observations. A substantive question call defines a CONTINUE target and supplies its reference question. The first assistant turn after the final substantive question defines a STOP target; for a trajectory without questions, its concluding assistant turn supplies the stopping state. Figure~\ref{fig:example} illustrates the action protocol.
    
    The corpus contains 962 turn records. Connected components based on shared case and account identifiers separate 856 supervised fine-tuning (SFT) training records from 106 validation records. One SFT training record has no scoreable information target; the remaining 855 are split into 770 RL training and 85 RL development contexts. RL training contains 658 CONTINUE and 112 STOP labels. Financial development results use the 106-record SFT validation set, with 91 CONTINUE and 15 STOP contexts across 13 case groups. This set is distinct from the 85-record RL development subset, and at least two of its entities appeared in earlier prompt calibration.
    
    All financial RL conditions initialize from the same Qwen3.5-4B SFT checkpoint, which is also evaluated as a reference. RL uses Trinity-RFT~\citep{pan2025trinity}, eight contexts per batch, five responses per context, and learning rate $5\times10^{-7}$. Each condition runs for two epochs and 192 updates with seed 42. Additional SFT and decoding parameters for the financial experiments appear in Appendix~\ref{app:protocol}.
    
    Evaluation uses greedy decoding with thinking disabled and DeepSeek-V4-Flash for question grading. We compare GRPO, GSPO-token (reported as GSPO), CISPO, RLOO, REINFORCE++, and a GRPO reference trained with decision and format rewards only. FinBACE is paired with GRPO, GSPO, and CISPO under their respective losses. GRPO and CISPO pairs are evaluated together; GSPO uses retrospectively matched outputs on identical contexts. SFT and the additional RL references use the same grading protocol in separate evaluation runs.
    
    The component study disables question credit ($\lambda_Q=0$) or branch credit ($\lambda_D=0$) in full-budget GRPO runs. Initialization, data, seed, reward, rollout budget, and 192 updates match the full method. A separate matched grading pass evaluates the parent, both component variants, and FinBACE under identical decoding settings. All component differences use this pass.

    \subsection{Metrics and uncertainty}
    
    WA is the mean question score over gold CONTINUE contexts on which the policy also predicts CONTINUE. WA-GH is the full-score fraction on the same subset. WC and WS measure accuracy on gold CONTINUE and STOP contexts, respectively. AA is overall branch accuracy, counting invalid financial decisions as errors. TR is the mean reward in Equation~\eqref{eq:reward}, including $q_i=1$ for a correct STOP. These measures distinguish question quality from branch accuracy.
    
    Paired 95\% percentile intervals use 2,000 cluster bootstrap resamples (Appendix~\ref{app:metrics}). Financial comparisons resample the 13 case groups, retaining all contexts within each sampled group. Paired differences preserve context-level correspondence, including the retrospectively matched GSPO outputs. Each training condition uses one seed, so the intervals measure evaluation-sample uncertainty conditional on the trained policies and recorded grader outputs, not training-seed variability.
    
    \subsection{Question quality and stopping measure different behavior}
    
    Table~\ref{tab:financial} shows that a high question-quality score does not imply correct stopping. RLOO achieves the highest WA among the standalone RL references, at 0.852, but stops correctly on only 4 of 15 STOP contexts. GSPO has a lower WA of 0.731 while correctly stopping on all 15. The decision-and-format GRPO reference also recognizes every STOP context, although its WA is 0.665. The question scores alone conceal these differences in stopping behavior.
    
    \begin{table}[t]
    \centering
    \caption{Financial development results on 106 contexts (91 CONTINUE, 15 STOP). WC and WS count correct branch decisions; AA is a percentage, and WA and TR are scores. Parent--FinBACE comparisons use matched evaluations, with retrospective matching for GSPO. SFT and the additional RL references use the same grading protocol in separate runs.}
    \label{tab:financial}
    \begin{tabular}{lrrrrr}
    \toprule
    \rowcolor{TableHead}
    Method & WA & WC & WS & AA & TR \\
    \midrule
    \rowcolor{ReferenceTint}
    SFT & 0.694 & 90/91 & 4/15 & 88.68 & 3.024 \\
    GRPO (decision + format) & 0.665 & 91/91 & 15/15 & 100.00 & 3.425 \\
    RLOO & 0.852 & 91/91 & 4/15 & 89.62 & 3.330 \\
    REINFORCE++ & 0.758 & 91/91 & 4/15 & 89.62 & 3.165 \\
    \midrule
    GRPO & 0.797 & 91/91 & 0/15 & 85.85 & 3.080 \\
    \rowcolor{MethodTint}
    GRPO + FinBACE & 0.835 & 91/91 & 15/15 & 100.00 & 3.717 \\
    \addlinespace
    GSPO & 0.731 & 91/91 & 15/15 & 100.00 & 3.528 \\
    \rowcolor{MethodTint}
    GSPO + FinBACE & 0.775 & 91/91 & 15/15 & 100.00 & 3.613 \\
    \addlinespace
    CISPO & 0.824 & 91/91 & 0/15 & 85.85 & 3.132 \\
    \rowcolor{MethodTint}
    CISPO + FinBACE & 0.857 & 91/91 & 0/15 & 85.85 & 3.132 \\
    \bottomrule
    \end{tabular}
    \end{table}

    With GRPO, FinBACE recovers stopping from 0/15 to 15/15 without losing a correct CONTINUE decision. WA rises from 0.797 to 0.835, a paired difference of 0.038 with a 95\% interval of $[-0.011,0.094]$. TR increases by 0.637, with an interval of $[0.544,0.733]$. The strongest effect in this comparison is branch recovery, accompanied by a higher question-quality point estimate.
    
    With GSPO, both policies correctly stop on all 15 STOP contexts, and FinBACE raises the WA point estimate by 0.044, with an interval of $[-0.027,0.128]$. With CISPO, WA rises from 0.824 to 0.857, while both policies continue on every STOP context. Its higher question-reward contribution is exactly offset by reduced format credit, leaving TR unchanged at 3.132; Appendix~\ref{app:protocol} gives the reward decomposition. Question-quality point estimates improve across the three parent pairs, while stopping recovery occurs under GRPO. Recovery differs across the tested parent losses.
    
    All financial RL policies produce parseable structured decisions on the 106 contexts, while SFT produces 105. The branch-accuracy differences are consequently not explained by invalid-decision parsing. Full format credit additionally requires a single question, so parseable responses can still lose format reward while receiving a question-quality score from the unchanged task grader.

    \begin{table}[t]
    \centering
    \caption{Matched component study on the 106-context financial development set. All configurations use GRPO with identical initialization, task reward, seed, rollout budget, and 192 updates. WC is 91/91 throughout. Scores come from a separate matched grading pass.}
    \label{tab:ablations}
    \begin{tabular}{@{}lccrrr@{}}
    \toprule
    \rowcolor{TableHead}
    Configuration & Question & Branch & WA & WS & TR \\
    \midrule
    GRPO & $\times$ & $\times$ & 0.797 & 0/15 & 3.080 \\
    Branch credit & $\times$ & $\checkmark$ & 0.758 & 15/15 & 3.585 \\
    Question credit & $\checkmark$ & $\times$ & 0.769 & 4/15 & 3.189 \\
    \rowcolor{MethodTint}
    FinBACE & $\checkmark$ & $\checkmark$ & 0.857 & 15/15 & 3.755 \\
    \bottomrule
    \end{tabular}
    \end{table}
    
    \subsection{Question and branch credit are complementary}
    
    The matched component study in Table~\ref{tab:ablations} distinguishes the two terms. Branch credit alone recovers all 15 stopping decisions but achieves WA 0.758. Adding question credit increases WA to 0.857, a difference of 0.099 with a paired 95\% interval of $[0.013,0.187]$. Question credit alone correctly stops on only 4 of 15 STOP contexts. Adding branch credit recovers the remaining 11 and raises WA by 0.088. The paired WS interval is $[0.467,0.938]$ on the $[0,1]$ scale, and the WA interval is $[0.042,0.139]$.
    
    Only the full estimator improves both stopping and question quality over GRPO in this study.

    \begin{table}[t]
    \centering
    \caption{Public RealMedConv test results for the initial Qwen3.5-4B model and the completed four-epoch RL policies. Each of 1,502 contexts from 400 held-out sessions receives three generations under the same evaluation protocol. WA and WA-GH condition on a correct CONTINUE decision. WC, WS, and AA are percentages; WA, WA-GH, and TR are scores.}
    \label{tab:medical}
    \begin{tabular}{lrrrrrr}
    \toprule
    \rowcolor{TableHead}
    Method & WA & WA-GH & WC & WS & AA & TR \\
    \midrule
    \rowcolor{ReferenceTint}
    Qwen3.5-4B & 0.343 & 0.197 & 98.03 & 1.67 & 72.37 & 1.845 \\
    GRPO & 0.771 & 0.655 & 100.00 & 0.00 & 73.37 & 2.586 \\
    \rowcolor{MethodTint}
    GRPO + FinBACE & 0.770 & 0.648 & 93.44 & 79.83 & 89.81 & 3.260 \\
    \bottomrule
    \end{tabular}
    \end{table}
    
    \subsection{Stopping recovery on public medical dialogues}
    \label{sec:medical}
    
    We evaluate FinBACE on the public RealMedConv dialogues used by Learn-to-Ask~\citep{wei2026grounded}, testing ask-or-stop learning beyond financial investigation. Preprocessing yields 5,744 training contexts from 1,596 sessions and 1,502 test contexts from 400 disjoint sessions. The test set contains 1,102 CONTINUE and 400 STOP contexts. Both RL conditions initialize from Qwen3.5-4B, independently of the financial SFT checkpoint, and share preprocessed information targets, data, prompts, task reward, GRPO loss, and the same local 27B Qwen auxiliary grader. Training uses four epochs (359 updates), batch size 64, five responses per context, learning rate $5\times10^{-7}$, and seed 42.
    
    The released action parser labels a response containing \texttt{<stop />} as STOP and any other response as CONTINUE. Evaluation samples three responses per context under shared decoding and grading settings, yielding 4,506 outputs per model. Exhausted grading failures retain zero content and format scores. Medical intervals resample the 400 source sessions, keeping all contexts and their three generations together. Appendix~\ref{app:protocol} provides decoding and grading details.
    
    The initial model stops correctly on only 1.67\% of gold STOP outputs. GRPO raises conditional WA from 0.343 to 0.771 but continues on every test context. FinBACE correctly stops in 958 of the 1,200 STOP outputs, raising WS to 79.83\% (paired difference 79.83 percentage points, 95\% interval $[76.08,83.58]$). Overall decision accuracy increases by 16.44 points, with an interval of $[14.09,18.73]$, and TR increases by 0.673, with an interval of $[0.579,0.766]$. WC decreases by 6.56 percentage points, with 3,089 of 3,306 CONTINUE outputs classified correctly.
    
\begin{figure}[t]
    \centering
    \includegraphics[width=0.9\linewidth]{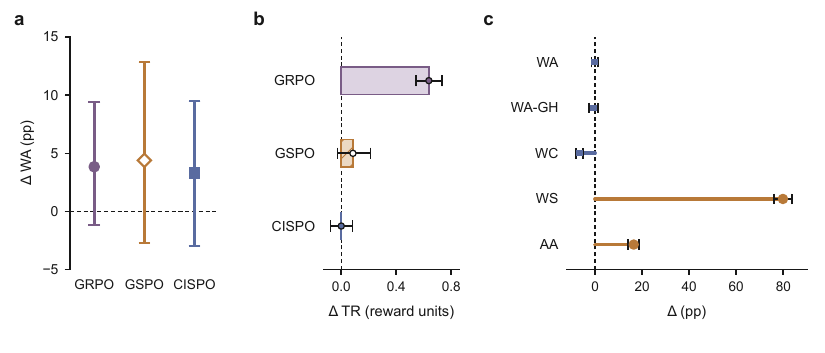}
    \caption{FinBACE--parent differences in financial question quality, financial task reward, and medical quality and branch accuracy. Capped whiskers show 95\% paired bootstrap intervals over 13 financial case groups or 400 medical sessions. WA and WA-GH differences are multiplied by 100; WC, WS, and AA differences use percentage points, and TR uses reward units. Open markers and hatching identify retrospective GSPO pairs. Intervals condition on the single-seed policies.}
    \label{fig:effects}
    \end{figure}

    Conditional WA changes by $-0.0018$, with a paired 95\% interval of $[-0.0151,0.0115]$. The quality scores are measured on each policy's correctly continued outputs, so they describe quality conditional on continuation rather than quality on an identical subset. Grading fails after retries for 6.17\% of applicable initial-model outputs, 1.24\% of GRPO outputs, and 2.23\% of FinBACE outputs; these cases remain in the reported scores. Figure~\ref{fig:effects} contrasts the conditional question-quality estimates with STOP recovery and the increase in overall branch-decision accuracy.
    
    The financial ablations separate the roles of question and branch credit. RealMedConv shows that the combined estimator also recovers stopping in independently trained policies under a different response protocol, extending the evidence beyond financial JSON actions.

\section{Conclusion}

We introduced FinBACE for learning evidence requests and stopping decisions in financial risk investigations. It preserves question-quality comparisons among eligible continuations and restores branch feedback after native advantage estimation, using existing task scores and labels. Financial component studies support the complementary roles of the two credit terms, and an independent public medical evaluation demonstrates stopping recovery under GRPO. FinBACE connects offline expert supervision to joint learning of evidence selection and investigation stopping.
    
    \FloatBarrier

    \begin{figure}[t]
    \centering
    \includegraphics[width=0.9\linewidth]{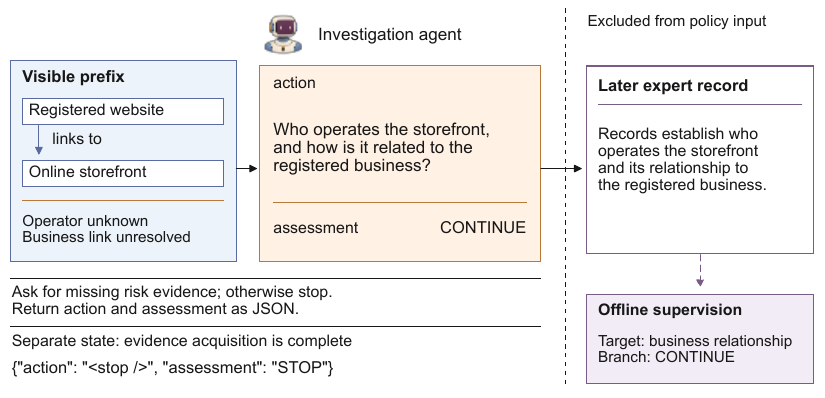}
    \caption{Financial investigation state and action protocol. This author-constructed vignette links an unresolved storefront relationship to a targeted evidence request. Later expert records supply an information target and CONTINUE label for the earlier prefix without entering its policy input. The instruction and STOP example are abridged English illustrations, not observed model predictions. STOP concludes evidence acquisition within the investigation workflow.}
    \label{fig:example}
    \end{figure}
    \FloatBarrier

\newpage
\FloatBarrier
\bibliographystyle{abbrvnat}
\bibliography{references}

\newpage
\appendix
\section{Expected Direction of Branch-Recovery Credit}
\label{app:branch}

Fix a context $x$ and its target branch. Let $y_1,\ldots,y_G$ be independent samples from $\pi_\theta(\cdot\mid x)$, and let $W$ be the event that every response has $d_i=0$. The parser and target label are fixed, so the set of responses counted as incorrect does not depend on $\theta$. Writing $b=b_\theta(x)$, independence gives
\begin{equation}
 \Pr_\theta(W\mid x)=(1-b)^G.
\end{equation}
To express the full-sequence contribution of branch credit in this idealized update, define
\begin{equation}
 g_D=-\frac{\kappa_x}{G}\mathbf{1}[W]
 \sum_{i=1}^G\nabla_\theta\log\pi_\theta(y_i\mid x).
\end{equation}
The score-function identity for the joint sampled group yields
\begin{align}
 \mathbb{E}[g_D\mid x]
 &=-\frac{\kappa_x}{G}\nabla_\theta\Pr_\theta(W\mid x)\\
 &=\kappa_x(1-b)^{G-1}\nabla_\theta b.
\end{align}
Equivalently, this expected correction is the gradient of $-\kappa_x(1-b)^G/G$. For a sufficiently small gradient-ascent step, its first-order contribution to $b$ is proportional to $\kappa_x(1-b)^{G-1}\|\nabla_\theta b\|^2$, which is nonnegative. This calculation explains how a same-sign correction can carry branch information even when centered task rewards are tied. The identity concerns the added credit term; it does not establish unbiased reward optimization or convergence under clipping and action masks.

\section{Credit Computation and Group Regimes}
\label{app:implementation}

Each training context produces five responses with a shared target branch. The task evaluator supplies decision correctness, question quality, and format credit for each response. FinBACE computes the native grouped advantage before constructing its two corrections. Financial question-credit eligibility requires a scoreable information target, a correct CONTINUE decision, full format credit, and a single question. Medical eligibility requires a correct CONTINUE decision, a valid grader result, and format score 1. The eligibility mask affects only the added question credit.

Question credit is zero when fewer than two responses are eligible or their score standard deviation does not exceed $\epsilon$. Otherwise, clipping, re-centering, and common rescaling preserve its zero sum and magnitude bound. Branch credit is activated only when every response misses the target branch. Its magnitude uses the empirical training-label frequency, which remains fixed throughout optimization. In a mixed group, the native estimator continues to compare correct and incorrect decisions, while question credit can strengthen comparisons among the eligible continuations. In all-correct groups, only eligible CONTINUE questions with varying scores can receive added credit.

The scalar correction is broadcast through each response's existing action-token mask and added to its native advantage. The combined advantage is not centered or normalized again. The same construction supplies credit to the PPO loss used by GRPO, the GSPO-token loss, and the CISPO loss. Importance ratios, clipping operations, and loss aggregation remain those of the parent implementation. The credit terms require linear-time statistics over the sampled group.

\section{Hindsight Targets and Question Scoring}
\label{app:scoring}

A financial example separates the recorded prefix from later expert evidence. The prefix contains the information available when the agent must act. Subsequent observations identify an information target for that earlier decision. The grader receives the prefix, the generated question, and the reference information, while the policy receives only the prefix. The target specifies what the investigation subsequently clarified, rather than an answer the policy must reproduce. A question can target any reference information point without requesting every fact collected later.

Figure~\ref{fig:example} illustrates a registered website linked to a storefront whose operator and relationship to the registered business remain unresolved. Asking about that relationship directly targets the information gap. A general inquiry about the business's legitimacy gives less precise coverage, while an inquiry about an unrelated attribute misses the reference topic. The rubric assigns 1 to a direct question, 0.5 to a related but indirect or overly broad question, and 0 to an unrelated or procedural question. It evaluates the information requested, rather than an assumption about the eventual risk outcome. A question can receive credit even when later evidence is favorable.

With a correct CONTINUE decision and full format credit, question scores of 0, 0.5, and 1 yield rewards of 2, 3, and 4 under Equation~\eqref{eq:reward}. FinBACE reuses those scores to compare eligible questions. For example, if the first three responses in a five-response group are eligible with scores $(0,0.5,1)$ and the remaining two are ineligible, Equation~\eqref{eq:quality} gives $(Q_1,Q_2,Q_3) \approx (-0.25,0,0.25)$ under the shared settings. The other responses receive zero question credit. Because at least one response chooses the correct branch, branch credit is zero for this group. The estimator ranks quality within the valid branch while retaining the parent's comparison of task rewards.

\section{Metric Aggregation and Paired Uncertainty}
\label{app:metrics}

Evaluation pools generated responses rather than averaging separate session scores. Let $\mathcal C$ and $\mathcal S$ denote responses from gold CONTINUE and STOP contexts, and let $\mathcal J_C=\{i\in\mathcal C:d_i=1\}$ denote correctly continued responses. With $N=|\mathcal C|+|\mathcal S|$, the reported metrics are
\begin{align}
 \mathrm{WA}
 &=\frac{\sum_{i\in\mathcal J_C}q_i}{|\mathcal J_C|},
 &
 \mathrm{WA\mbox{-}GH}
 &=\frac{\sum_{i\in\mathcal J_C}\mathbf{1}[q_i=1]}{|\mathcal J_C|},\\
 \mathrm{WC}
 &=\frac{\sum_{i\in\mathcal C}d_i}{|\mathcal C|},
 &
 \mathrm{WS}
 &=\frac{\sum_{i\in\mathcal S}d_i}{|\mathcal S|},\\
 \mathrm{AA}
 &=\frac{\sum_{i\in\mathcal C\cup\mathcal S}d_i}{N},
 &
 \mathrm{TR}
 &=\frac{\sum_{i\in\mathcal C\cup\mathcal S}R_i}{N}.
\end{align}
WC, WS, and AA are multiplied by 100 when reported as percentages. The conditional quality set $\mathcal J_C$ differs from the training eligibility set $\mathcal E$: evaluation also retains correctly continued responses with lower format credit. Conditional quality and branch accuracy thus describe separate parts of the policy. An always-CONTINUE policy can obtain a strong WA while missing every STOP decision.

For each paired comparison, the bootstrap draws case groups or source sessions with replacement and uses the same sampled units for both policies. A sampled financial case group retains all its contexts. A sampled medical session retains every context and all three responses generated for each context. Metrics are recomputed from the pooled responses in each resample, followed by the FinBACE-minus-parent difference. The reported interval uses the 2.5th and 97.5th percentiles of 2,000 differences. This preserves dependencies within an investigation or dialogue and the correspondence between evaluated policies. The recorded policies and grader outputs are held fixed.

The financial component study uses bootstrap seed 42; the optimizer comparison uses seeds 43 and 48 for WA and TR, respectively. Medical intervals use seed 42. These seeds control evaluation resampling, while all training conditions use seed 42. The GSPO comparison aligns prior outputs by context; GRPO, CISPO, and component comparisons use matched grading passes.

\section{Additional Experimental Details}
\label{app:protocol}

\subsection{Financial training and evaluation}

SFT uses two epochs, learning rate $10^{-5}$, batch size 16, and LoRA rank 8 with scaling 32 and dropout 0.05. Financial RL rollouts use temperature 1 and prompt/response limits of 4,096/512 tokens. Evaluation uses greedy decoding with thinking disabled and prompt/response limits of 8,192/512 tokens for all financial policies. Inference batch size is 1 for SFT and 8 for RL policies. The four component policies share cached scores for identical grader inputs.

The CISPO pair illustrates why a higher WA need not increase TR. Across the 106 contexts, the total question score increases from 75 to 78, adding six reward units through the question term in Equation~\eqref{eq:reward}. Total format credit decreases from 91 to 85, exactly offsetting this gain. Both policies correctly continue on all 91 CONTINUE contexts and miss all 15 STOP contexts. Each therefore receives a total reward of 332 and $\mathrm{TR}=332/106\approx3.132$.

\subsection{Medical training and evaluation}

The medical training set contains 4,148 CONTINUE and 1,596 STOP contexts. Evaluation uses temperature 1, top-$p$ 1, and a 256-token response limit. The shared local 27B Qwen grader uses deterministic decoding, a 384-token limit, thinking disabled, and two retries for invalid score responses. Exhausted grading failures receive zero content and format scores and remain in metric aggregation. Question-credit eligibility follows Appendix~\ref{app:implementation}.

The paired WA-GH difference is $-0.0064$, with a 95\% interval of $[-0.0244,0.0120]$. As a post-hoc diagnostic, the mean of WC and WS rises from 50.00\% under GRPO to 86.63\% with FinBACE. This equal weighting of the two branches provides a supplementary view of decision performance.

\section{Discussion and Limitations}
\label{app:discussion}

The results distinguish question quality from stopping behavior. FinBACE recovers stopping under GRPO, while its CISPO variant attains a higher question-quality point estimate without changing the always-CONTINUE policy. The benefit therefore also depends on how the parent objective uses the corrected advantage. In the medical comparison, stopping recovery is accompanied by lower CONTINUE accuracy. Evaluating both branches makes this tradeoff visible.

The evaluation measures decisions on recorded prefixes. Financial results are development estimates on the SFT validation set, including entities previously exposed to prompt calibration. The bootstrap intervals resample case groups or medical sessions with the single-seed policies and grader outputs held fixed; they measure evaluation-sample uncertainty, not variation across training runs. Prospective evaluation over complete investigations can test whether these changes reduce unnecessary requests and expert workload while preserving the evidence needed for a final assessment.

\end{document}